\documentclass[runningheads]{llncs}
 
\usepackage{accv}
\usepackage{accvabbrv}
\usepackage{graphicx}
\usepackage{booktabs}
\usepackage[accsupp]{axessibility}
\usepackage[pagebackref,breaklinks,colorlinks,citecolor=accvblue]{hyperref}
\usepackage{orcidlink}

\usepackage{multirow}
\usepackage[table]{xcolor}

\usepackage{wrapfig}
\usepackage[most]{tcolorbox}

\begin{document}

\title{Label by Looking, Steer by Thinking:\newline Visual Concept Labeling and Intervention} 

\titlerunning{Visual Concept Labeling and Intervention}

\author{Patrick Ramos\orcidlink{0009-0000-2035-8729} \and
Yuta Nakashima\orcidlink{0000-0001-8000-3567} \and
Noa Garcia\orcidlink{0000-0002-9200-6359}}

\authorrunning{P.~Ramos et al.}

\institute{The University of Osaka\\
\email{\{patrickramos@is.ids, n-yuta@im.sanken, noagarcia@ids\}.osaka-u.ac.jp}}

\maketitle

\begin{figure}[h]
    \centering
    \includegraphics[width=\linewidth]{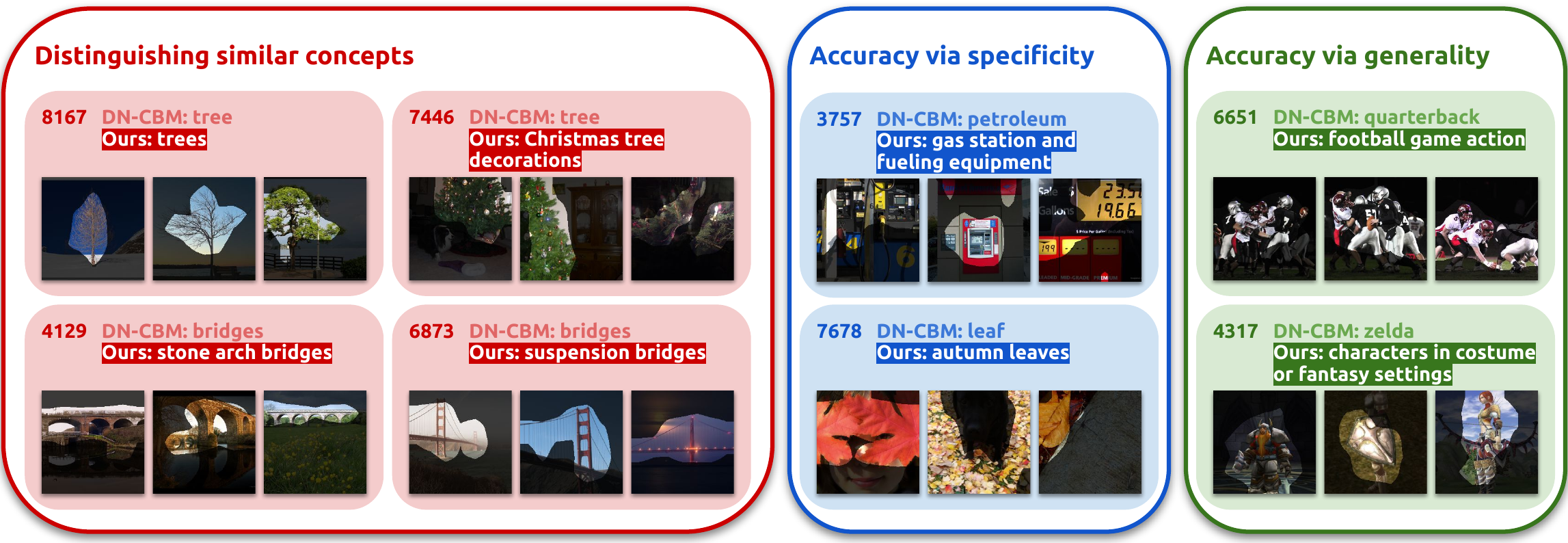}
    \caption{Compared to prior work, our open-ended concept labels are able to distinguish between similar concepts and describe specific and general concepts that are not easily captured by fixed vocabularies.}
    \label{fig:cases}
\end{figure}
\vspace{-30pt}
\begin{abstract}
  Concept-based representations that decompose images into sets of disentangled visual concepts increase interpretability and enable precise feature intervention. However, most approaches interpret concepts using a limited pre-defined vocabulary, require training on curated concept label data, or generate multiple images for hypothesis testing. Furthermore, they manually inspect concepts to determine which ones should be intervened on. We propose a modular framework for automatic concept labeling and intervention which uses a visually grounded captioner and an LLM to 1) label concepts in an open-ended, training-free manner that does not require multiple image generations; and 2) identify features to intervene on without manual inspection. We use our pipeline to label concepts in an SAE and show that compared to labels from pre-defined vocabularies, our open-ended labels are more expressive and descriptive of nuanced concepts.
  We further evaluate our pipeline on feature intervention by mitigating shortcut features in image classification,
  demonstrating competitive and improved results without manually identifying concepts to ablate. Code is available at \url{https://github.com/patrick-john-ramos/label-by-looking}
\end{abstract}
\section{Introduction}

Deep learning-based image representations \cite{he2016deep, caron2021emerging, radford2021learning} have gained ubiquity in computer vision as the basis for tasks such as classification \cite{krizhevsky2012imagenet}, image generation \cite{rombach2022high}, and text generation \cite{liu2023visual}. However, despite their utility, deep learning representations are typically polysemantic, as multiple features activate a single unit \eg cat faces and front views of cars \cite{olah2017feature, olah2020zoom}. These dense representations are theorized to exhibit superposition, where models assign semantics to combinations of units rather than individual ones to increase representational capacity \cite{elhage2022superposition}. Because of this, it is difficult to interpret the semantics contained by image representations. Polysemanticity also complicates feature intervention or steering, where dimensions in the representation are increased or decreased to achieve particular effects \eg reducing reliance on certain features in classification \cite{bau2020understanding}, increasing the presence of certain semantics in image generation \cite{bau2018visualizing, Jahanian*2020On}.

One approach to addressing polysemanticity is to decompose image representations into human-interpretable concepts \cite{rao2024discover, bhalla2024interpreting, gandelsman2024interpreting, joseph2025steering}. Such \emph{concept decomposition} methods re-express image embeddings as sparse linear combinations of interpretable concepts
\eg horizontal stripes, snow. The resulting concept representation, which can be thought of as a vector encoding the strength of presence of each concept in the \emph{concept dictionary}, is monosemantic. 
The disentanglement makes it easier to interpret the semantics a model learned to encode, which in turn helps identify which features should be intervened on to achieve a desired effect and allows steering a feature without affecting others \cite{koh2020concept, rao2024discover, bhalla2024interpreting, gandelsman2024interpreting}. This steering ability makes concept decomposition methods especially useful in applications such as addressing shortcut learning \cite{rao2024discover, bhalla2024interpreting}.

While concept decomposition methods help with both interpretability and intervention, each of these areas leaves room for improvement. Many concept decomposition methods embed text representations of concepts from large \emph{concept vocabularies}\footnote{We use \emph{concept dictionary} to refer to the concepts the decomposition method learned to project image representations to and \emph{concept vocabulary} to refer to a bank of possible concepts available to the method when creating the dictionary.} and either label 
concepts from 
an unlabeled dictionary through similarity search \cite{rao2024discover} or directly use them as the labeled concept dictionary
\cite{bhalla2024interpreting,gandelsman2024interpreting}. In both cases, the concept vocabulary is pre-defined, and even when it is large, the choice of vocabulary impacts the ability to capture the semantics learned by the model \cite{rao2024discover,bhalla2024interpreting}. For instance, even the top $20$k most frequent English words are insufficient to capture specific concepts or the nuances between them \cite{rao2024discover}, such as only having the label ``bridge'' to describe separate ``arch bridge'' and ``suspension bridge'' concepts. While we can turn to neuron description methods \cite{hernandez2022natural, bai2025interpret, shaham2024multimodal} for open-ended labeling, such methods require explicitly training on image-concept label pairs \cite{hernandez2022natural} or extra compute to generate auxiliary synthetic images to judge proposed descriptions during the labeling process \cite{bai2025interpret, shaham2024multimodal}.

Furthermore, prior work in concept decomposition usually manually inspect concepts to identify which ones to steer. For example, when suppressing the influence of backgrounds on animal classification, practitioners would look for background features and turn them off \cite{rao2024discover, bhalla2024interpreting, gandelsman2024interpreting}. 
This could be time-consuming especially when considering that concept dictionaries often contain thousands of concepts, and while heuristics such as taking only the highest weighted concepts \cite{rao2024discover} can narrow down candidates, these may be overly restrictive.
Steering concepts can be inferred without manual inspection from activation patterns and correlations \cite{choi2025conceptscope,joseph2025steering}, but some of these approaches require group annotations \cite{joseph2025steering}. More importantly, these methods do not account for the fact that which features should be steered is often a case-by-case decision by the practitioner.

To further address the limitations of pre-defined vocabularies and manual inspection in concept decomposition methods, we propose a modular framework to automatically label and intervene on concepts. Given a concept decomposition method, our framework captions each concept's top activating images from a probing dataset with a visually grounded captioner and aggregates the captions into concept labels with an LLM. This approach describes concepts in an open-ended manner without a pre-defined concept vocabulary, training on labeled concept data, or generating auxiliary images for hypothesis testing. Then, given an intervention task, we prompt an LLM to identify which concepts should be steered. Using an LLM allows us to 
inspect the relationship between concepts and the task at hand without manually reviewing them.

We demonstrate that our natural language concept labels are competitive with and more accurate than other approaches on neuron description tasks. We then label an SAE trained on a CLIP \cite{radford2021learning} ResNet-50 \cite{he2016deep} as a representative concept decomposition method and show that the open-endedness of our labels can distinguish between similar concepts and is expressive enough to describe specific and broad concepts that cannot sufficiently be described by pre-defined vocabularies. Additionally, we conduct shortcut feature mitigation on Waterbirds \cite{Sagawa*2020Distributionally} 
as an intervention task and show that our approach is more capable of identifying shortcut features than similar methods, all without the need for manual inspection of concepts.
\vspace{-5pt}
\section{Related Work}
\vspace{-5pt}
\subsection{Concept decomposition}

Concept decomposition methods re-express image representations as a combination of concepts, often formulated as sparse linear sums of concept activation vectors (CAVs) \cite{kim2018interpretability}, where each CAV corresponds to a distinct visual concept. 

Methods can either be \emph{concept-supervised} or \emph{self-supervised}. Concept-\hspace{0pt}supervised methods construct a concept vocabulary beforehand, convert concepts to CAVs to create the concept dictionary, and map images to the CAVs. The CAVs can be created by finding the vector normal to the decision boundary between images exhibiting or lacking a concept \cite{yuksekgonul2023posthoc}, embedding text representations of the concept \cite{bhalla2024interpreting, gandelsman2024interpreting}, or computing the activation pattern of the concept across a probing set of images \cite{oikarinen2023labelfree}. Then, image representations are mapped to CAVs through a direct \cite{yuksekgonul2023posthoc, gandelsman2024interpreting} or learned \cite{oikarinen2023labelfree, bhalla2024interpreting} projection. 

Self-supervised methods on the other hand learn an unlabeled concept dictionary first by disentangling embeddings into CAVs and interpret the concepts post-hoc. They are a form of dictionary learning \cite{fel2023holistic}, where the method learns both the dictionary of atomic concepts and the representations of images in terms of the dictionary items. This consists of jointly learning a set of CAVs and a projection matrix through methods such as K-Means \cite{ghorbani2019towards}, PCA \cite{zhang2021invertible, graziani2023concept}, non-negative matrix factorization (NMF) \cite{zhang2021invertible, fel2023craft, shafran2025decomposing}, and SAEs \cite{rao2024discover, stevens2025sparse, zaigrajew2025interpreting, joseph2025steering, thasarathan2025universal}.

Our experiments in concept labeling are primarily focused on self-supervised concept decomposition methods, particularly SAEs, as they don't inherently include concept labels. Meanwhile, we explore both concept- and self-supervised concept decomposition methods in our intervention experiments.

\subsection{Labeling disentangled concepts}

\begin{table}[t]
    \centering

    \caption{Comparison to prior work. Our approach provides open-ended labels without training or generating extra images for hypothesis testing.}
    \label{tab:related_work}
    \begin{tabular}{lccc}
        \toprule
        Method & Open-ended & Training-free & No aux generation \\
        \midrule
        NetDissect \cite{bau2017network} & $\times$ & \checkmark & \checkmark \\
        Compositional Explanations \cite{mu2020compositional} & $\times$ & \checkmark & \checkmark \\
        CLIP-Dissect \cite{oikarinen2023clipdissect} & $\times$ & \checkmark & \checkmark \\
        MILAN \cite{hernandez2022natural} & \checkmark & $\times$ & \checkmark \\
        DnD \cite{bai2025interpret} & \checkmark & \checkmark & $\times $\\ 
        MAIA \cite{shaham2024multimodal} & \checkmark & \checkmark & $\times$ \\
        DN-CBM \cite{rao2024discover} & $\times$ & \checkmark & \checkmark \\
        Ours & \checkmark & \checkmark & \checkmark \\
        \bottomrule
    \end{tabular}
\end{table}

Labeling distinct concepts is similar to the task of neuron description \cite{bau2017network, hernandez2022natural, oikarinen2023clipdissect, bai2025interpret}, as both can be considered units of activation. 
We review prior work in \cref{tab:related_work}. The simplest approach involves manually inspecting highly activating example images and patches \cite{zeiler2014visualizing, zhou2015object} and visualized features \cite{zeiler2014visualizing, olah2017feature, olah2020zoom, goh2021multimodal}; however, this is time-consuming when there are thousands of features. The earliest automated methods \cite{bau2017network, mu2020compositional} compared thresholded activation maps to segmentations of images of concepts. As this is limited to the scope of the concept-annotated images, other works have suggested working with concepts without paired images \cite{oikarinen2023clipdissect} or training on concept data to provide natural language descriptions for any new concepts \cite{hernandez2022natural} seen afterwards. Since the latter requires training, leveraging large pretrained models has been proposed as a training-free solution \cite{oikarinen2023clipdissect, bai2025interpret, shaham2024multimodal}. However, some such methods generate several images to test proposed concept labels, requiring more compute. As we will show in \cref{sec:class_labels}, we can achieve better performance without the need for image generation.

Within self-supervised concept decomposition methods, particularly SAEs, many works still manually label concepts by inspecting highly activating examples \cite{stevens2025sparse, thasarathan2025universal}. DN-CBM \cite{rao2024discover} labels SAE concepts from the last layer of a CLIP \cite{radford2021learning} encoder via a similarity search with a large vocabulary.
This method however only works with CLIP-like models and, as stated earlier, is limited by the expressiveness of the vocabulary.
Our approach proposes concept labels in an open-ended manner without the limitations of training or auxiliary generation from other neuron description methods.

\vspace{-5pt}
\subsection{Feature intervention with disentangled concepts}
\vspace{-5pt}
Feature intervention, or steering, allows users to edit a model's weights or activations to alter its behavior without fine-tuning. Steering has been used in image generators to 
alter the content \cite{bau2018visualizing} or properties \cite{Jahanian*2020On} of generated images and to reduce the impact of shortcut features \eg correlated backgrounds in animal classification\cite{hernandez2022natural}. 
Concept decomposition methods are more suitable than traditional neural networks for intervention since their disentanglement allows altering activations or weights without affecting more than what was intended.

Several methods have explored the removal of shortcut features in image classification \cite{koh2020concept, rao2024discover, bhalla2024interpreting, gandelsman2024interpreting}. However, such methods usually manually inspect concepts to ablate \cite{rao2024discover, bhalla2024interpreting, gandelsman2024interpreting}, which can be problematic as the concept space is often prohibitively large.
Heuristics such as selecting concepts most weighted by the next layer \cite{rao2024discover} or measuring the differences in activation between data subsets \cite{joseph2025steering} can narrow down the concepts to check, but these can either miss out on relevant features or require special annotations for dividing the data.
ConceptScope\cite{choi2025conceptscope} uses SAEs to identify biases without manual inspection through scores based on activation patterns and statistics, but such statistics assume shortcuts follow certain distributions and fail to consider the practitioner's choice of whether or not to view a feature as a shortcut.

In our work, we focus on intervention to mitigate shortcut features, a task associated with domain adaptation \cite{Sagawa*2020Distributionally, arjovsky2020invariant, kirichenko2023last, liu2021just,wu2023discover, arefin2024unsupervised, sarridis2025mavias}. 
Of these methods, MAVias \cite{sarridis2025mavias} draws the most comparison as they also leverage an LLM to identify shortcut features.
However, domain adaptation methods differ from feature intervention as they typically mitigate shortcut features only during training.

\section{Method}
\vspace{-5pt}

We present a modular framework for labeling concepts without a pre-defined concept vocabulary, training, or auxiliary data generation; and concept intervention without the need to manually inspect concepts. 
We review concept decomposition methods (\cref{sec:concept_decomp}) and explain the concept labeling (\cref{sec:labeling}) and intervention (\cref{sec:intervention}) modules of our framework.

\subsection{Preliminaries: Concept decomposition}
\label{sec:concept_decomp}
We focus on concept decomposition methods that operate on 
patch embeddings.\footnote{We use patch embeddings to refer to both patches in ViTs and grid features in CNNs. 
} Given a representation $z_p \in \mathbb{R}^{D}$ for patch 
token $p$ from a specific layer of an image encoder $f$, where $D$ is the dimensionality at the layer, a concept decomposition method encodes $z_p$ to a large sparse concept representation $c_p \in \mathbb{R}_{+}^{D'}$, where $D' = \lambda D$ with $\lambda$ being an expansion factor. As some methods are trained on the final representation of a model (\eg the last layer of a ResNet-50 \cite{he2016deep} without a classifier head), to compute patch representations we skip the pooling layer and apply the remaining transformations to each patch individually. We use the average of $c_p$ over all patches as an image's global concept representation $\tilde{c}$.

\subsection{Concept labeling}
\label{sec:labeling}

\begin{figure}[t]
    \centering
    \includegraphics[width=\linewidth]{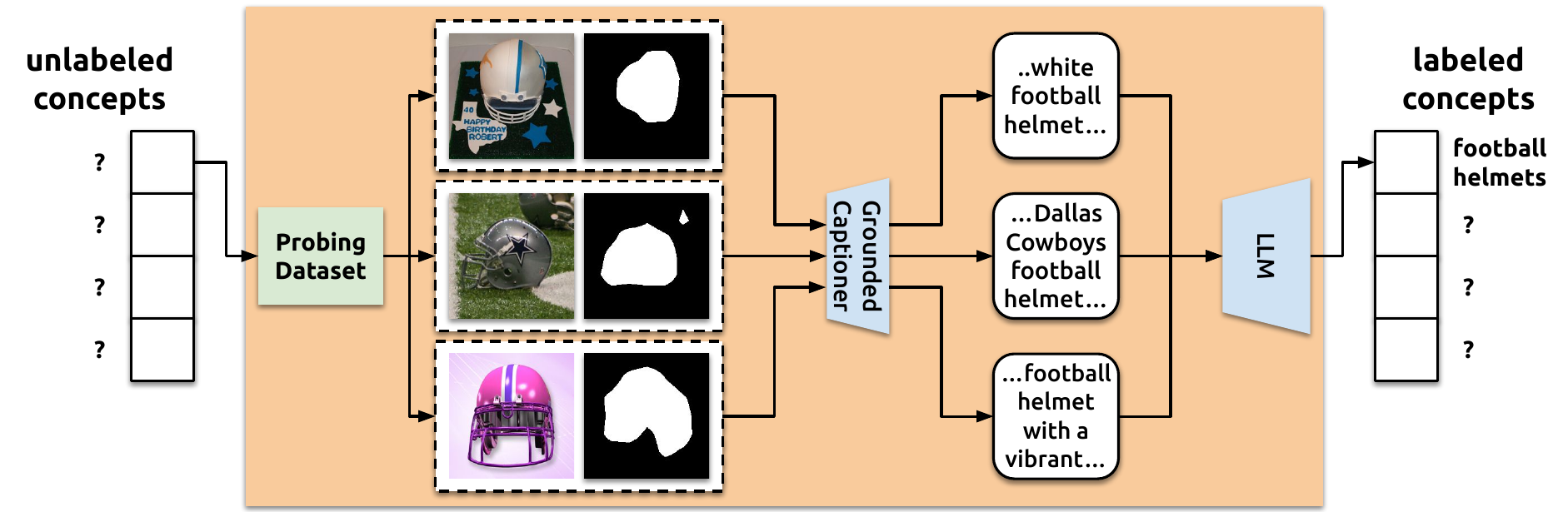}
    \caption{Concept labeling pipeline. Given a concept, we select the top activating images from a probing dataset and generate masks from their concept activations. We then perform grounded captioning using the images and their masks. Captions are prompted into an LLM to determine the common visual concept.}
    \label{fig:labeling}
    \vspace{-10pt}
\end{figure}

\begin{figure}[t]
    \centering
    \includegraphics[width=\linewidth]{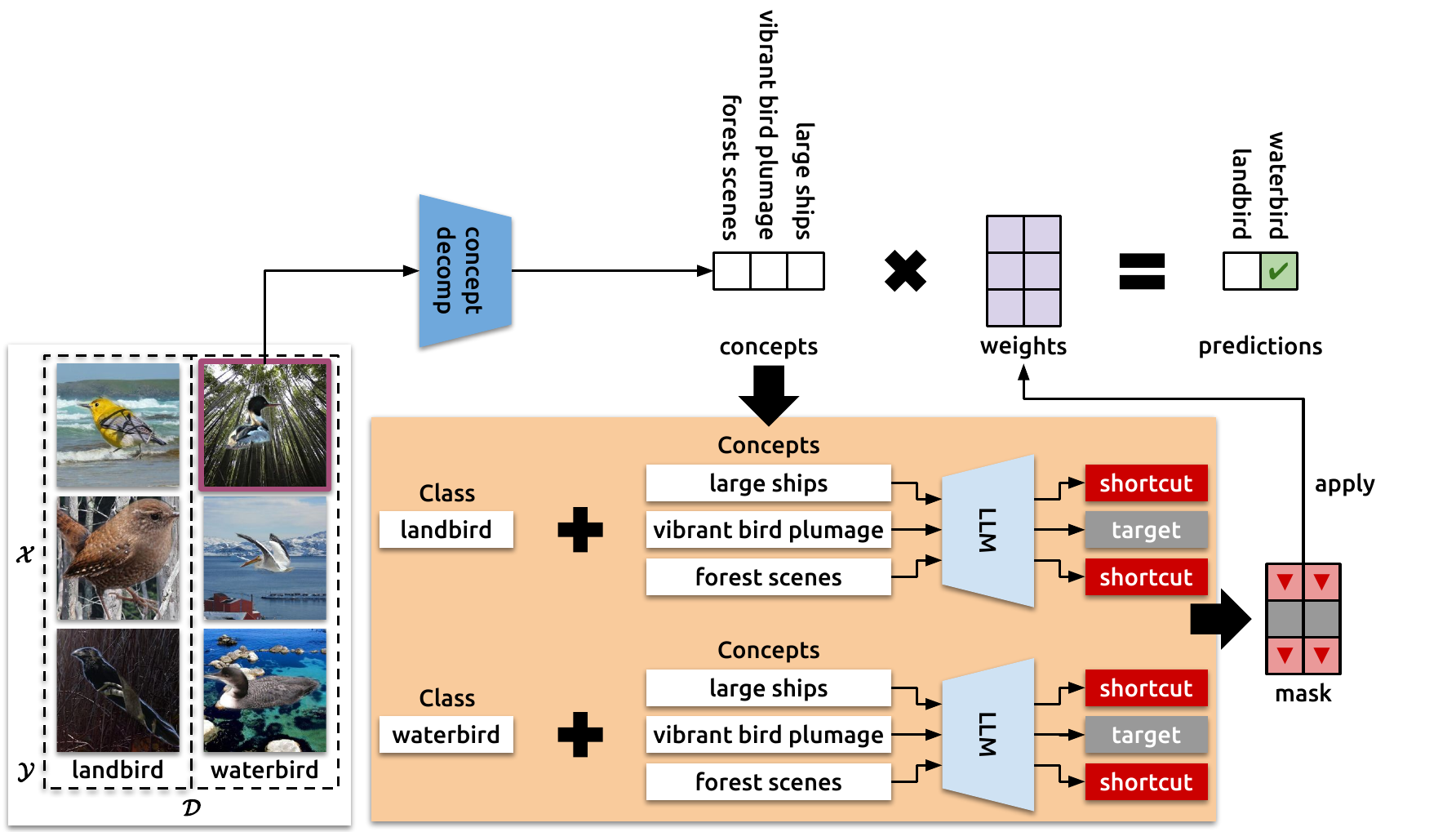}
    \caption{Concept intervention pipeline. Given a dataset that may contain shortcut features, an LLM is queried to identify which concepts are shortcuts for which classes. The resulting shortcut information can be leveraged for intervention. In this case, we demonstrate intervention on classification weights.}
    \label{fig:intervention}
\end{figure}

We present our concept labeling pipeline in \cref{fig:labeling}. The concepts of self-supervised concept decomposition methods do not inherently come labeled, so we label them with a visually grounded captioner and an LLM.

For concept $k$, we query a probing dataset $\mathcal{P}$ to find the set $\mathcal{E} \subset \mathcal{P}$ of the top $N$ maximally activating images, \ie $\tilde{c}_k(x)$ is among the $N$ largest in $\mathcal{P}$ for all $x \in \mathcal{E}$. Our goal is to find the common semantic concept among the images. 

As processing $N$ images jointly may be difficult, we process $N$ equivalent text representations instead by captioning the images. Note that a concept often activates on only certain patches of the image, and that an image usually contains multiple concepts. Therefore, simply captioning all the images and extracting a concept from them risks finding the wrong concept. Thus, we caption images with a visually grounded captioner $C(x,m)$, where $m$ is a mask indicating which region of the image should be captioned. 
To create masks, for each image we resize the concept's activation map to the image's size with bilinear interpolation and threshold the map with Otsu's method \cite{otsu1975threshold}. The images and masks are then captioned with $C$ to produce $N$ captions. Lastly, we prompt an LLM to identify the concept common among the captions, leveraging the common knowledge learned by LLMs from their large training corpora.

\subsection{Concept intervention}
\label{sec:intervention}

Now with interpretable concept labels, given an intervention task we can intervene on the concept representations $c$ to change downstream behavior. We illustrate our intervention pipeline in \cref{fig:intervention}. In our work we specifically study shortcut feature mitigation.

Consider a classification dataset $\mathcal{D} = \{(x, y)\}$ consisting of images $x \in \mathcal{X}$ and the corresponding labels $y \in \mathcal{Y}$, where $\mathcal{X}$ is the set of images, $\mathcal{Y}$ is the set of labels, $y$ is in the set $\Omega$ of all possible labels, and there may exist unknown shortcut features connecting the features of $X$ (\eg background, color) to $Y$, alongside target (non-shortcut) ones\footnote{We use \emph{shortcut}/\emph{target} rather than \emph{spurious}/\emph{core} as the former reflects that the spuriousness of a feature-class correlation is practitioner-dependent rather than inherent to data.}. We reintroduce the image encoder $f: \mathcal{X} \rightarrow \mathbb{R}^D$, in which the concept decomposition method is inserted at any layer. A classifier may also be placed on top of the concept decomposition method instead of using the original model's classification head.

Our goal is to identify concepts $k$ for each label $y$ which are shortcuts without manual inspection, and we again leverage LLMs. For each label-concept combination $(y, k)$, we prompt an $\text{LLM}$ to determine whether or not $k$ is a target feature for $y$, formulated as $s_{y,k} = \text{LLM}(y, l_k) \in \{0, 1\}$, where $l_k$ is the label of concept $k$. A $1$ indicates the concept is target, while $0$ indicates it is shortcut. From this we can create the set of all concepts that are deemed shortcuts with respect to the class, denoted as  $\mathcal{S}_y = \{k \mid s_{y,k} = 0\}$. 

To save computational costs, we implement the prompting in batches where the LLM is given one class and multiple concepts until all desired combinations are covered. However, we observe that in the presence of several concepts, extremely irrelevant concepts make shortcut features look like target ones in comparison, leading to large numbers of shortcut features missing from $\mathcal{S}_y$. To reduce misclassifications, prior to target/shortcut classification we filter concepts to those with a mutual information of at least $\theta$ to create a reduced concept set $\{ k \mid \text{I}(k, y) \ge \theta \}$. This results in the LLM only seeing concepts reasonably tied to the classification task. Compared to prior heuristics which only take the top five concepts by classifier weight per class\cite{rao2024discover}, using mutual information casts a wider net of candidates while still keeping concepts relevant. 

After identifying shortcut features, we can mitigate their effect on classification by removing them from an image $x$. This can be done in the concept representation space \cite{marks2025sparse} or in the weight space of the next layer \cite{rao2024discover, bhalla2024interpreting}; we focus on a common scenario where a classifier with
weight $W \in \mathbb{R}^{\vert \Omega \vert \times D'}$ is trained on the concept representations \cite{rao2024discover,bhalla2024interpreting}. Each weight $W_{y,k}$ is set to $0$ if $k \in \mathcal{S}_y$.

\vspace{-5pt}
\section{Experiments}

\subsection{Concept labeling}
\subsubsection{Setup}

Unless otherwise stated, we label concepts using the ImageNet val set as the probe dataset, Qwen2.5-VL 3B Instruct \cite{bai2025qwen25vltechnicalreport}\footnote{\url{https://huggingface.co/Qwen/Qwen2.5-VL-3B-Instruct}} as our visually grounded captioner and Qwen3-8B \cite{yang2025qwen3technicalreport}\footnote{\url{https://huggingface.co/Qwen/Qwen3-8B}} as our LLM for combining captions. We follow Lian \etal~\cite{lian2025describe} when using Qwen2.5-VL by feeding both masked and cropped images to the VLM so it can focus on the masked area while still gathering context outside the mask. Meanwhile, we prompt Qwen3 with a five-shot prompt to extract concepts from 20 captions per concept. The concept extraction prompt is provided in the supplementary material.

\vspace{-10pt}
\subsubsection{Testing with annotated data}

\begin{table}[t]
    \begin{minipage}[t]{0.58\textwidth}
        \centering
\caption{BERTScores for labeling neurons from the AlexNet-ImageNet subset of MILANNOTATIONS \cite{hernandez2022natural}.}
\label{tab:milannotations}

\begin{tabular}[t]{lcc}
    \toprule
    Method & Training-free & BERTScore \\
    \midrule
    NetDissect\cite{bau2017network} & \checkmark & $0.24$ \\
    CE\cite{mu2020compositional} & \checkmark & $0.01$ \\
    MILAN captioner\cite{hernandez2022natural} & $\times$ & $0.34$ \\
    MILAN\cite{hernandez2022natural} & $\times$ & $0.38$ \\
    Ours & \checkmark & $0.31$ \\
    \bottomrule
\end{tabular}

    \end{minipage}
    \hfill
    \begin{minipage}[t]{0.40\textwidth}
        \centering
\caption{CLIP and MPNet cosine similarity between neuron labels from the last layer of an ImageNet-trained ResNet-50 and ImageNet class names.}
\label{tab:rn50}
\begin{tabular}[t]{lcc}
    \toprule
    Method & CLIP & MPNet \\
    \midrule
    MILAN\cite{hernandez2022natural} & $0.708$ & $0.279$ \\
    DnD\cite{bai2025interpret} & $0.796$ & $0.459$ \\
    Ours & $0.803$ & $0.545$ \\
    \bottomrule
\end{tabular}

    \end{minipage}
\end{table}

We present results on MILANNOTATIONS\cite{hernandez2022natural} in \cref{tab:milannotations}. MILANNOTATIONS is a neuron-label dataset comprised of the top 15 activating images with activation masks alongside three human-annotated labels for $20$k neurons across 7 models of various architectures and datasets. We evaluate on $1{,}152$ neurons from an ImageNet-pretrained AlexNet with BERTScore \cite{Zhang*2020BERTScore:} following prior work \cite{hernandez2022natural}. 

While we considerably outperform methods that use fixed vocabularies, we slightly trail behind the open-ended MILAN and its captioner-only variant. However, both versions of MILAN are trained on the rest of MILANNOTATIONS and have thus seen similar data. We achieve close performance without having been explicitly trained on any of the ${\sim}19$k remaining neuron-labels pairs.

\vspace{-10pt}
\subsubsection{Testing with class labels}
\label{sec:class_labels}

We 
label neurons of the last layer of an ImageNet-trained ResNet-50. As each neuron corresponds to an ImageNet class, we can compare our concept labels to them using CLIP ViT-B-16 \cite{radford2021learning} and MPNet \cite{song2020mpnet} text cosine similarity. We report results in \cref{tab:rn50}, comparing only to methods that generate labels in an open-ended manner. We outperform prior work in both CLIP and MPNet similarity, despite not training on neuron-label data like MILAN or relying on multiple image generations like DnD.

\vspace{-10pt}
\subsubsection{Labeling concept decomposition methods}
\label{sec:label_dncbm}

\begin{table}[t]
    \centering
    \caption{CLIP similarity with CAVs (CLIP$_\text{CAV}$) and activating image patches (CLIP$_\text{img}$), and mutual nearest neighbors (MNN) for concept labels assigned to the SAE of DN-CBM.}
    \begin{tabular}{lccc}
        \toprule
        Method & CLIP$_\text{CAV}$ & CLIP$_\text{img}$ & MNN  \\
        \midrule
        DN-CBM \cite{rao2024discover} & $0.135$ & $0.129$ & $0.127$ \\
        DN-CBM (+SpLiCE \cite{bhalla2024interpreting})& $0.139$ & $0.125$ & $0.144$ \\
        Ours & $0.055$ & $0.147$ & $0.168$ \\
        \bottomrule
    \end{tabular}
    \label{tab:vs_dncbm}
\end{table}

We evaluate the applicability of our labeling pipeline to concept decomposition methods. We label concepts learned by the SAE of DN-CBM \cite{rao2024discover}, which was trained on CC3M \cite{sharma2018conceptual} from the last layer of a CLIP ResNet-50, and compare to labels assigned by DN-CBM. DN-CBM labels SAE concepts by finding the most similar words among CLIP-Dissect's\cite{oikarinen2023clipdissect} vocabulary of the $20$k most frequent English unigrams to the SAE decoder weights, which serve as CAVs and are in CLIP space as part of the decomposition.

We report results in \cref{tab:vs_dncbm}. 
We evaluate concept labels by measuring their average CLIP similarity with their corresponding CAVs, which we refer to as CLIP$_\text{CAV}$. Our proposed concept labels score lower than DN-CBM, though this is not entirely surprising as DN-CBM explicitly optimizes labels according to this metric.

Because concepts are still grounded in images, we also report the CLIP similarity between concept labels and the concepts' top activating images, reported as CLIP$_\text{img}$. For a given concept, we select up to the top $20$ activating examples, then compute patch-wise features and concept representations. For each image, we take patch features which activate the concept and average them. We then further average the averaged patch representations and compare to the CLIP embedding of the concept label. We evaluate on ImageNet test, outperforming DN-CBM ($+0.018$) and demonstrating that our method is more capable of describing visually grounded concepts.

\begin{wrapfigure}[22]{r}{0.3\textwidth}
    \centering
    \includegraphics[width=\linewidth]{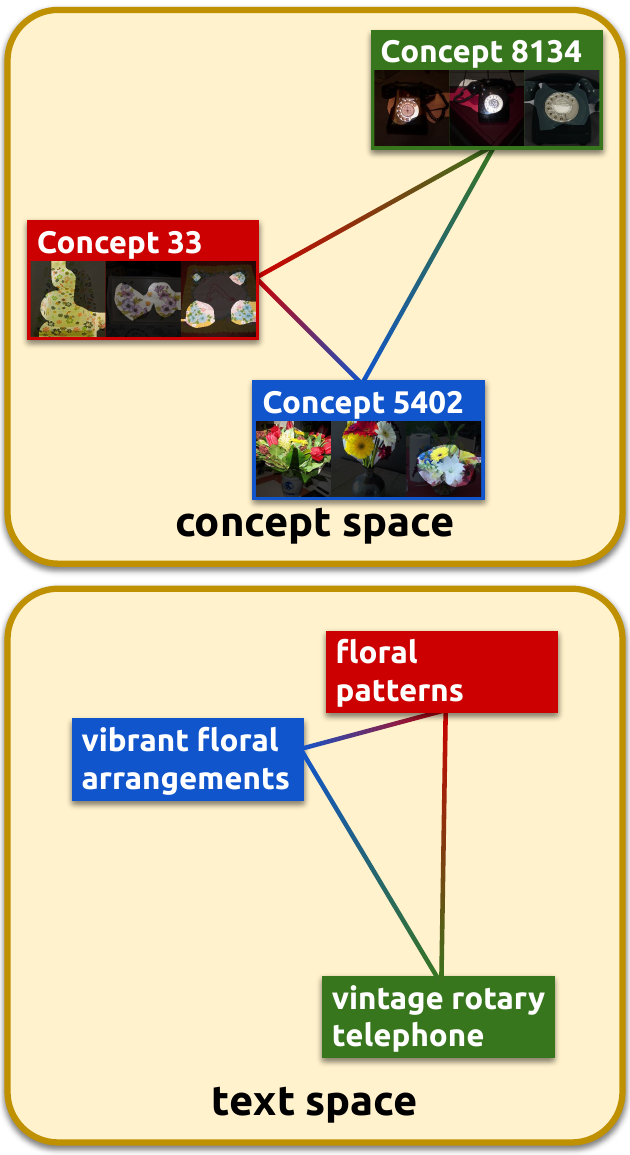}
    \caption{Motivation for evaluating concept labels with MNN. The semantic structure of concepts and labels should match.}
    \label{fig:mnn}
\end{wrapfigure}

Ultimately, what is most important is not that the embedding of a concept label directly matches the CAV, but rather that the concept labels are semantically structured in a way parallel to their CAV counterparts, as illustrated in \cref{fig:mnn}.
Both the concept labels and CAVs are representations of the same underlying visual environment, meaning that in the ideal scenario where the labels accurately describe the concepts, their representations relative to each other should generally align.
We therefore additionally measure concept quality with Mutual Nearest Neighbors (MNN), which measures the average percentage of top $k$ neighbors which are shared for items embedded in two different spaces. We embed concept labels with Qwen3-Embedding-8B\cite{zhang2025qwen3embeddingadvancingtext} while keeping CAVs in their original CLIP space and use $k=600$, roughly $10\%$ of the active concepts in the SAE. We establish a random MNN baseline of $0.095 \pm 0.001$ by shuffling labels and CAVs. We see even larger gains ($+0.041$) in this setting, showing that our concept labels can better describe the concepts of the SAE. We further demonstrate the effectiveness of our approach with user studies and a fidelity metric in the supplementary material.

To test whether our approach's improvements are due to its open-ended approach and not simply due to a larger vocabulary, we expand DN-CBM's vocabulary from $20$k to $26$k by combining it with SpLiCE's \cite{bhalla2024interpreting} (DN-CBM + SpLiCE), which even includes bigrams for increased expressivity. While a richer concept set raises DN-CBM's CLIP$_\text{CAV}$ ($+0.004$), this is trivial as adding more concepts will naturally include better candidates for text-matching. More importantly, it still lags behind our method in describing actual image semantics ($-0.022$ CLIP$_\text{img}$) and capturing the structure of the concept space ($-0.024$ MNN).

\vspace{-10pt}
\subsubsection{Comparing concept labels}
We qualitatively compare concept labels from DN-CBM and our method in \cref{fig:cases}. For each concept, we show the concept index, the assigned concept label from both methods, and the top three activating examples from ImageNet test. We darken regions of the image that do not activate the concept. Our open-ended labeling improves upon pre-defined vocabularies in three ways. Firstly, our method better distinguishes between similar concepts. DN-CBM labels concepts $4129$ and $6873$ as both ``bridges'' while our approach differentiates arch bridges from suspension bridges.
The open-ended nature of our approach also allows for more specific labels. Although ``petroleum'' relates to concept $3757$, ``gas station and fueling equipment'' is a more appropriate description. 
Lastly, the expressiveness of our labels can describe broader concepts that are difficult to describe with fixed vocabularies. Armed with only single words, DN-CBM assigns ``quarterback'' to concept $6651$, while our approach can express that the concept is more generally ``football game action''.
We show more qualitative examples in the supplementary material.

Our method can partially fail when it explains only a part of the concept. For instance, our method may propose ``close-up views of animals and hands'' as opposed to DN-CBM's ``hug'' when the concept is hugging animals.
In this example, even DN-CBM only describes half of the concept. Our method may also focus on lower level features, such as proposing ``reflective surfaces and shiny objects'' for a concept about water drops.

\begin{figure}[t]
    \centering
    \includegraphics[width=\linewidth]{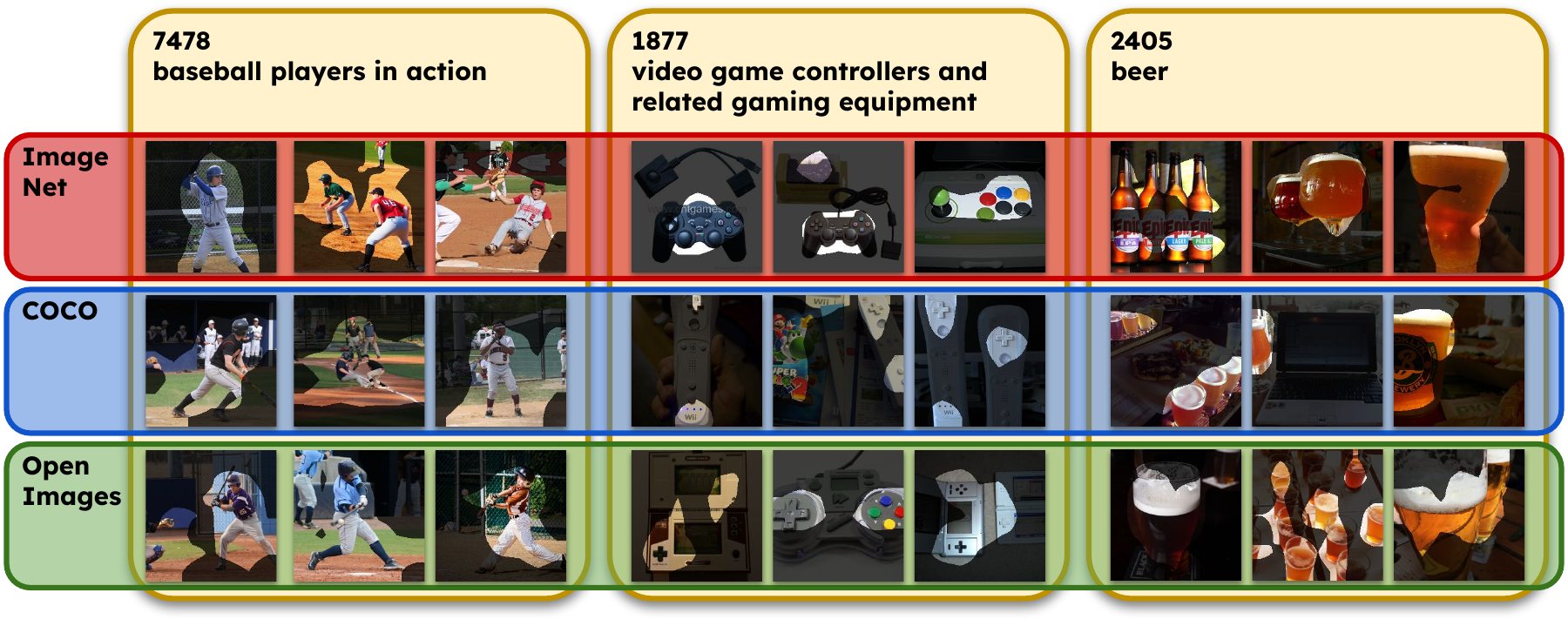}
    \caption{Our concept labels for the DN-CBM SAE with top activating examples from ImageNet test \cite{deng2009imagenet}, COCO 2014 val \cite{lin2014microsoft}, and Open Images V4 val \cite{kuznetsova2020open}.}
    \label{fig:label_generalizability}
\end{figure}

\vspace{-10pt}
\subsubsection{Concept label generalization}

As the expressivity of the concept labels is affected by the breadth of the probing dataset, we test the ability of our concept labels created with ImageNet val to generalize to images in other datasets or splits. We show the top activating images from ImageNet test \cite{deng2009imagenet}, COCO 2014 val \cite{lin2014microsoft}, and Open Images V4 val \cite{kuznetsova2020open} in \cref{fig:label_generalizability} for DN-CBM concepts alongside our labels. We observe that while made using images from ImageNet val, our labels can generalize to and still describe images in other splits and datasets.

\vspace{-10pt}
\subsubsection{Interpreting vision models with concept labels}
\label{sec:label_quality}
\begin{figure}[t]
    \centering
    \includegraphics[width=0.48\linewidth]{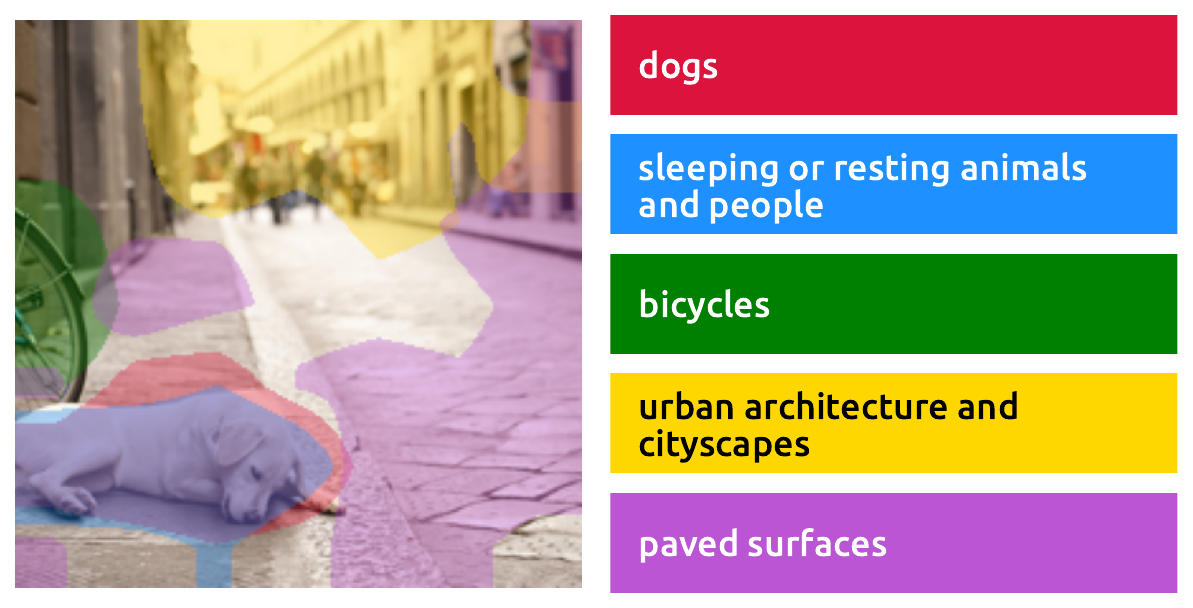}
    \includegraphics[width=0.48\linewidth]{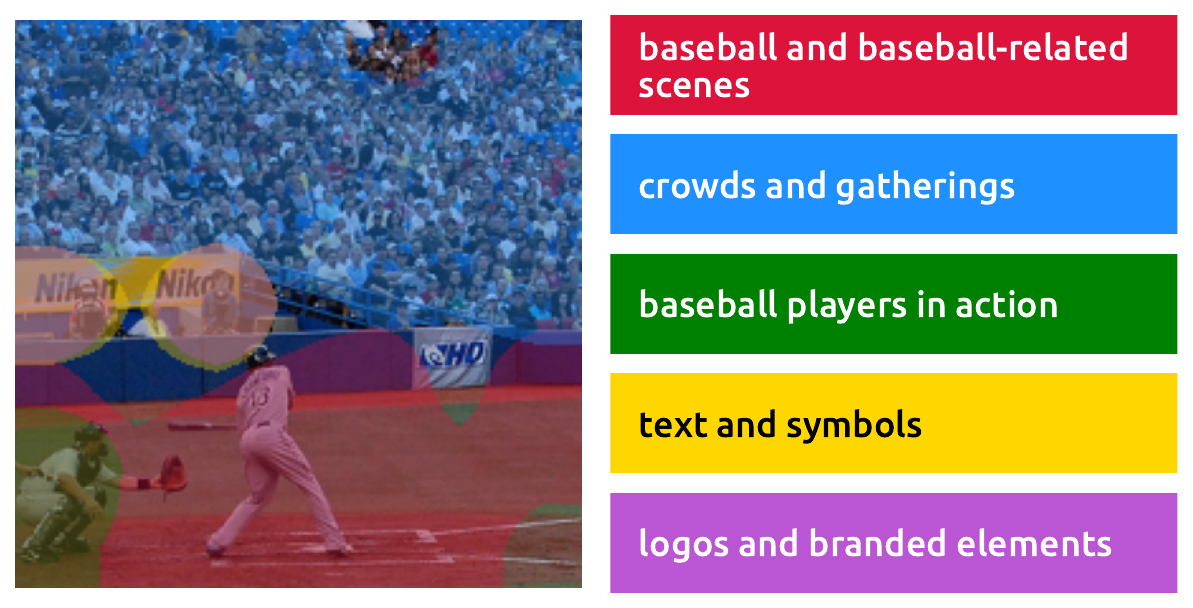}
    \caption{Images from COCO 2014 val \cite{lin2014microsoft} visualized with select concepts. Each concept is color-coded and overlaid on the image.}
    \label{fig:concepts_per_image}
\end{figure}
We visualize COCO 2014 val \cite{lin2014microsoft} images with select concepts in \cref{fig:concepts_per_image}. We see the concept labels are able to describe the visual concepts in the image, specifically the areas their respective concepts activate on. The labels are also able to explain multiple concepts that activate on the same spot in the image \eg  ``dogs'' and ``sleeping or resting animals \ldots'' both activate on the sleeping dog in the left image.
These results demonstrate the ability of our labeling pipeline to interpret vision models.

\vspace{-10pt}
\subsubsection{Explainability in image classification}
We subset ImageNet \cite{deng2009imagenet} using the classes from Imagenette \cite{howard2020fastai}\footnote{We do not use Imagenette directly as it mixes images from the ImageNet train and val splits.}, a rearranged ImageNet subset of 10 easily distinguishable classes, and train a linear classifier on top of concept representations following the DN-CBM \cite{rao2024discover} setup for Waterbirds \cite{Sagawa*2020Distributionally} described in \cref{sec:intervention_setup}. We use a learning rate of $1\mathrm{e}{-3}$ and an $L_1$ sparsity coefficient of $1$. As Imagenette consists of easily separable classes, our classifier achieves $99.8\%$ val accuracy.

\begin{figure}[t]
    \centering
    \includegraphics[width=0.48\linewidth]{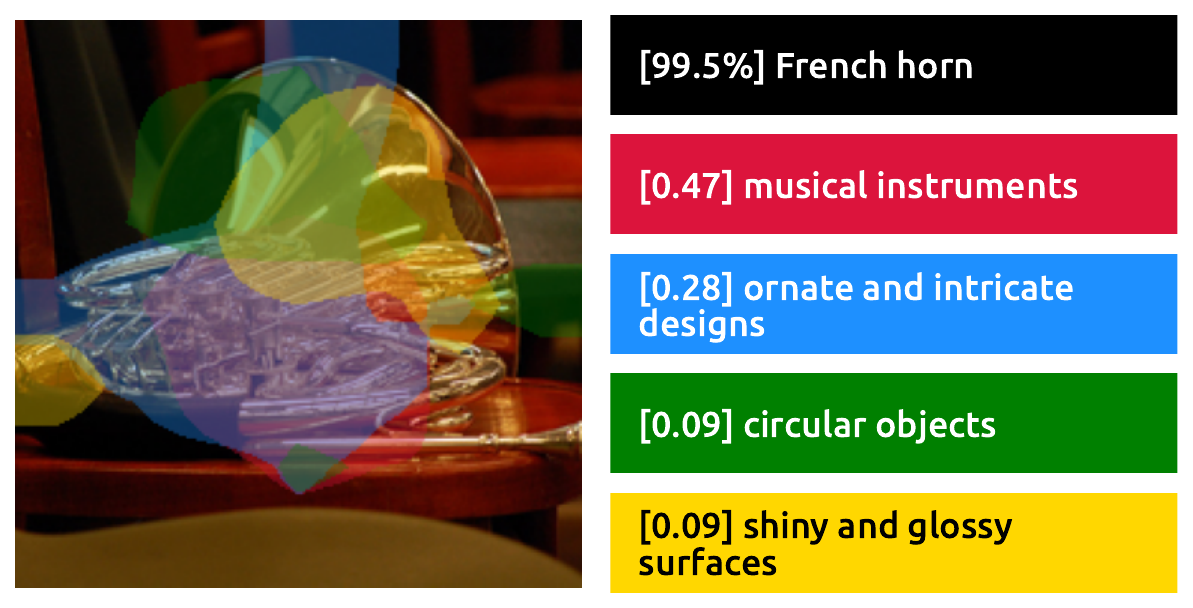}
    \includegraphics[width=0.48\linewidth]{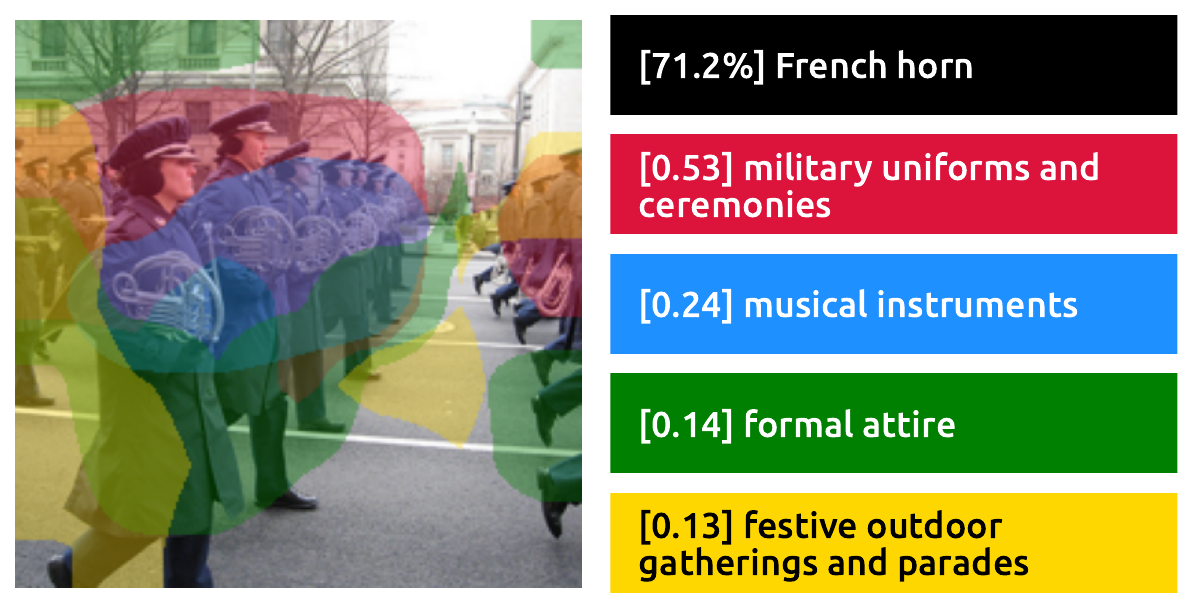}
    \caption{Images from Imagenette \cite{howard2020fastai} with predictions from a linear layer trained on concept representations. To the right of each image, we show the predicted label, the softmax probability of the prediction, and four select concepts that contributed to the classification alongside the products of the concepts' activations and the classifier's weights for the concepts. Each concept is overlaid on the image with a unique color.}
    \label{fig:image_explanations}
\end{figure} 
We present images from our Imagenette val set overlaid with select concepts that contributed towards the model's prediction in \cref{fig:image_explanations}. 
Similar to what was shown previously, the labels are descriptive of the image and the regions their concepts activate on. Furthermore, even though the two images are of the same ``French horn'' class, we can see how different concepts in each image can contribute to class prediction. For the left image, we observe contributions from concepts describing the object itself, and its design, shape, and material. Meanwhile in the right image, we can see how the surrounding context and tangentially related concepts contribute towards the classification. These examples show that the concepts labeled by our pipeline are useful for explainable image classification. 
Additionally, we show examples for explaining image captioners in the supplementary material.

\vspace{-5pt}
\subsection{Concept intervention}

\begin{table}[t]
    \caption{Feature intervention on Waterbirds \cite{Sagawa*2020Distributionally}. The WGA per row is highlighted in \colorbox{red!20}{red} and the best WGA per concept decomposition method is \underline{underlined}. \{L/W\}@\{L/W\} refers to land/waterbird on land/water background.}
    \label{tab:waterbirds}
    \scriptsize
    \centering
    \begin{tabular}{lccc|ccccc}
        \toprule
        
        \multirow{2}{5em}{Concept decomp} & \multirow{2}{5em}{\centering Labels} & \multirow{2}{6em}{\centering Intervention} & \multirow{2}{5em}{\centering Inspect labels?} & \multicolumn{2}{c}{Majority groups} & \multicolumn{2}{c}{Minority groups} & \multirow{2}{3em}{\centering Avg Acc} \\
         & & & & L@L & W@W & L@W & W@L &  \\
        \midrule
        DN-CBM & - & - & - & 99.0 & 90.5 & 75.0 & \cellcolor{red!20} 58.7 & 95.8 \\
        DN-CBM & DN-CBM & DN-CBM & Yes & 96.6 & 85.8 & 85.8 & \cellcolor{red!20} 73.1 & 93.6 \\
        DN-CBM & DN-CBM & Ours & No & 92.3 & 91.0 & \cellcolor{red!20} 63.6 & 79.4 & 90.7 \\
        DN-CBM & - & ConceptScope & No & 96.5 & 42.2 & 89.7 & \cellcolor{red!20} 15.1 & 83.3 \\
        DN-CBM & Ours & Ours & No & 96.4 & 86.8 & 84.6 & \cellcolor{red!20} \underline{75.1} & 93.5 \\
        \midrule
        SpLiCE & - & - & - & 98.1 & 86.7 & 76.6 & \cellcolor{red!20} 43.1 & 94.2 \\
        SpLiCE & SpLiCE & SpLiCE & Yes & 94.2 & 88.3 & 75.8 & \cellcolor{red!20} \underline{60.3} & 91.8 \\
        SpLiCE & SpLiCE & Ours & No & 94.3 & 82.6 & 80.4 & \cellcolor{red!20} \underline{60.3} & 90.8 \\
        \bottomrule
    \end{tabular}

\end{table}

\subsubsection{Setup} 
\label{sec:intervention_setup}

We evaluate our concept intervention method on the SAE from DN-CBM and SpLiCE on Waterbirds \cite{Sagawa*2020Distributionally}.
Waterbirds is a binary classification dataset consisting of landbird and waterbird segmentations from CUB\cite{wah2011caltech} pasted onto land and water backgrounds from Places\cite{zhou2017places} such that water/landbirds are on water/land backgrounds respectively $95\%$ of the time. Evaluating on Waterbirds consists of reporting both 1) the average accuracy on each bird-background subset weighted by their proportion in the training set and 2) the worst group accuracy (WGA) among the subsets, typically waterbirds on land backgrounds or landbirds on water backgrounds. 

For DN-CBM's SAE, we train a linear layer without bias with cross entropy loss on the concept representations.
To reproduce DN-CBM, we keep the manually inspected target concepts from the five largest classifier weights per class and set the rest to $0$. When working with our proposed labels, we set $\theta=0.1$.
For intervention with SpLiCE \cite{bhalla2024interpreting}, we train a logistic regression classifier on the concept representations.
The classifier in this setup only has one set of weights rather than one per class, so we choose the intersection of target features across classes as our target features and treat the rest as shortcuts. We set $\theta=0.015$ for SpLiCE experiments.
Classifier training hyperparameters are provided in the supplementary material.

For all experiments, we use Llama 3.1 8B Instruct \cite{grattafiori2024llama}\footnote{\url{https://huggingface.co/meta-llama/Llama-3.1-8B-Instruct}} as our LLM for identifying intervention features. We repurpose the relevant feature identification prompt from MAVias \cite{sarridis2025mavias} from identifying shortcuts during optimization to finding shortcut features for intervention, grouping concepts into batches of $10$. The prompt is shown in the supplementary material.

\vspace{-10pt}
\subsubsection{Results}

Since DN-CBM only inspects the top five concepts per class by design, it only identifies six target concepts to keep in the classifier. Meanwhile, our method is able to automatically investigate more concepts and identifies 14 target concepts, more than twice the number identified by DN-CBM. Ablating the remaining shortcut concepts affects the model since they all have non-zero weights in the classifier prior to ablation.

We report feature intervention results in \cref{tab:waterbirds}. Within DN-CBM experiments, using both our labels and our intervention provides the best WGA. We also try our intervention technique using DN-CBM concept labels but find that it leads to lower WGA, which may be due to them being less descriptive of the actual concepts as shown in \cref{sec:label_dncbm}. 
Using the ``bias'' concepts identified by ConceptScope results in lower WGA and average accuracy. 
Within SpLiCE experiments, our approach yields the same amount of WGA improvement compared to SpLiCE's while also having higher accuracy in the other minority group. While our average accuracy deviates from the baseline more than other approaches, we are only $0.1$ points within range of DN-CBM and 1 point away from SpLiCE. %
As a random baseline, we randomly assign which of the mutually informative concepts are target and shortcut, keeping the number of target and shortcut features the same as those identified with our framework. This results in $4.1$ test WGA and $81.4$ test average accuracy on Waterbirds, indicating that our selection of shortcut and target features is effective.

\vspace{-5pt}
\subsection{Ablations}

We ablate the captioner, LLM for concept extraction, number of captions, and probing dataset in \cref{tab:ablation}. We report the mean MNN with standard deviation across three runs for each setup. These results indicate that the framework is both largely robust and above random performance but can still improve with changes to the components. Our framework also outperforms a variant where we do not mask images ($0.163$ MNN) and one where we directly ask the VLM for concept labels ($0.157$ MNN).
\vspace{-5pt}

\begin{table}[h]
    \footnotesize
    \centering
    \caption{Ablation study with changed components in \colorbox{Orange}{orange}. As a modular framework, our system is robust to but can still improve with changes to components.}
    \begin{tabular}{ccccc}
        \toprule
        Captioner & LLM & Captions & Probe & MNN \\
        \midrule
        Qwen & Qwen & 20 & ImageNet val & $0.168 \pm 0.001$ \\
        \colorbox{Orange}{DAM} & Qwen & 20 & ImageNet val & $0.162 \pm 0.001$ \\
        Qwen & \colorbox{Orange}{Llama}  & 20 & ImageNet val & $0.159 \pm 0.002$ \\
        Qwen & Qwen & \colorbox{Orange}{10} & ImageNet val & $0.166 \pm 0.001$  \\
        Qwen & Qwen & 20 & \colorbox{Orange}{Open Images V4 val} & $0.170 \pm 0.001$ \\
        \bottomrule
    \end{tabular}
    \label{tab:ablation}
\end{table}
\vspace{-20pt}
\section{Conclusion}

We present a modular framework to automatically label concepts in visual concept decomposition methods and intervene on them in a controlled manner. Without requiring a pre-defined concept vocabulary, training on labeled concept data, or generating auxiliary images, our concept labeling pipeline is capable of producing concept labels that describe concepts more faithfully than prior work. Meanwhile, our intervention pipeline is able to automatically select candidate concepts for intervention without any manual inspection. The expressivity of our open-ended concept labels can distinguish between similar concepts and accurately describe specific and general concepts difficult to label with fixed vocabularies. Lastly, as our framework is modular, our pipeline can improve with developments in grounded captioning and LLMs.
\vspace{-10pt}
\subsubsection{Acknowledgements} This work was partly supported by JSPS KAKENHI No. 23H00497 and 24K20795, JST ASPIRE Grant No. JPMJAP2502, and JST FOREST Grant No. JPMJFR216O. The authors would also like to thank Yankun Wu, Tong Xiang, Lu Wei, Miguel Chua, Miguel Roco, Errol Suarez, Jude Regorgo, Ryan Ramos, and Daniel Kruse for their support in the user studies.

\bibliographystyle{splncs04}
\bibliography{main}

\clearpage

\appendix

\setcounter{section}{0}
\setcounter{figure}{0}
\setcounter{table}{0}
\renewcommand{\thefigure}{\Roman{figure}}
\renewcommand{\thetable}{\Roman{table}}

\begin{center}
  {\Large\bfseries\boldmath Label by Looking, Steer by Thinking:\\ Visual Concept Labeling and Intervention\par}\vskip .15cm
  {\large\bfseries Supplementary Material\par}\vskip .8cm
\end{center}

\begin{figure}[th]
    \centering
    \includegraphics[width=0.24\linewidth]{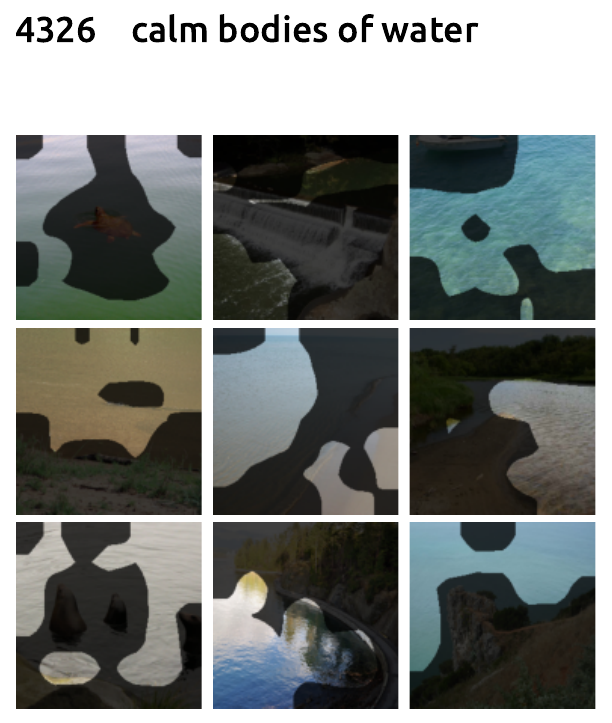}
    \includegraphics[width=0.24\linewidth]{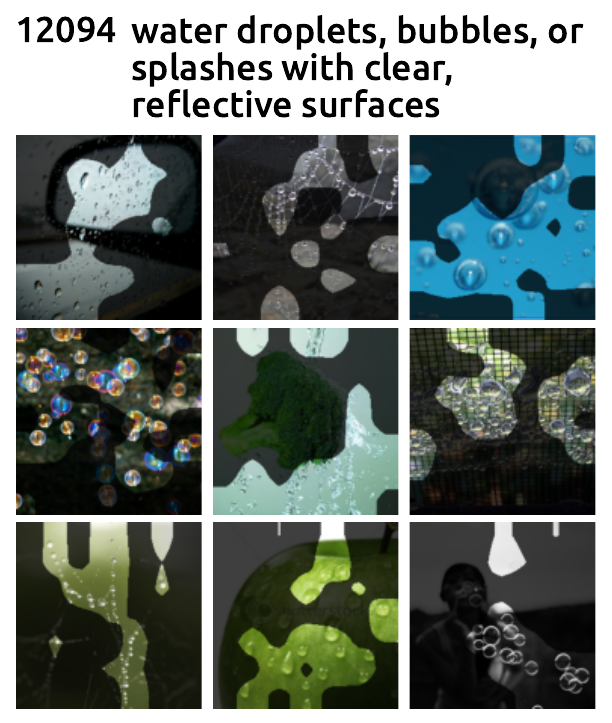}
    \includegraphics[width=0.24\linewidth]{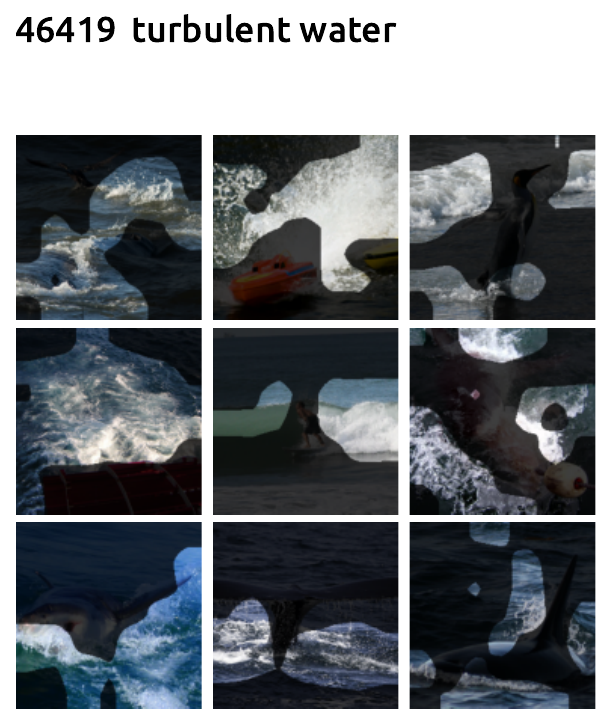}
    \includegraphics[width=0.24\linewidth]{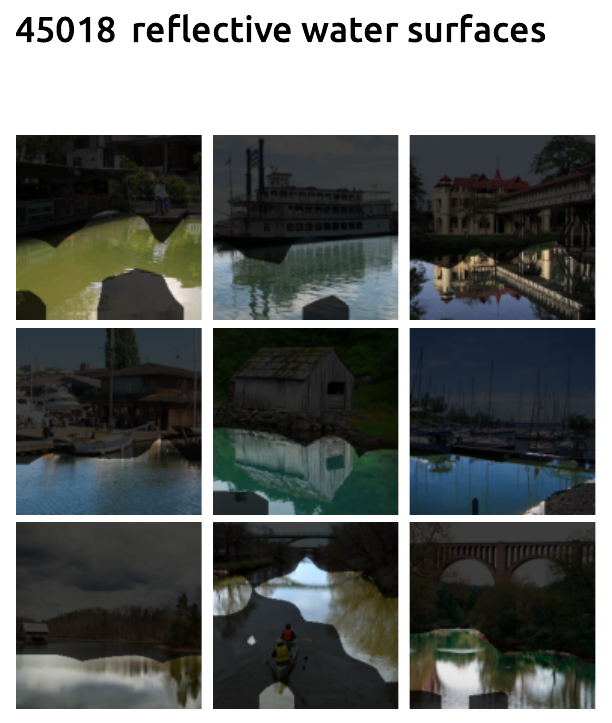}
    \\
    \includegraphics[width=0.24\linewidth]{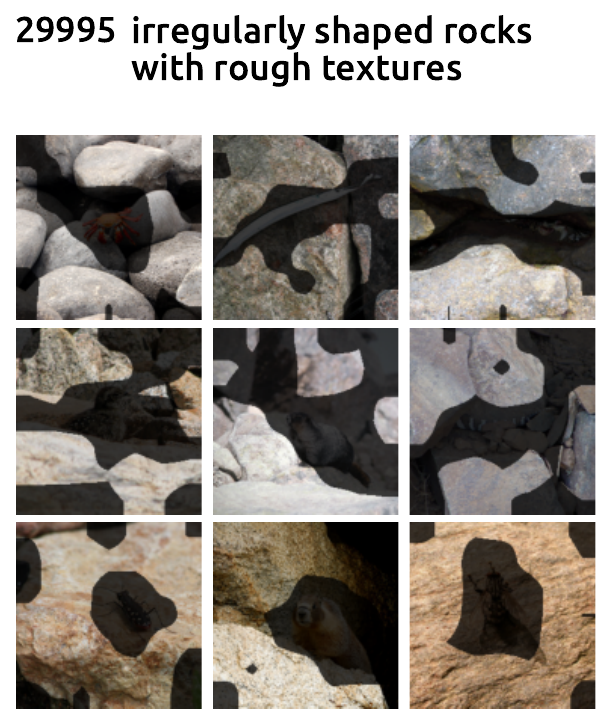}
    \includegraphics[width=0.24\linewidth]{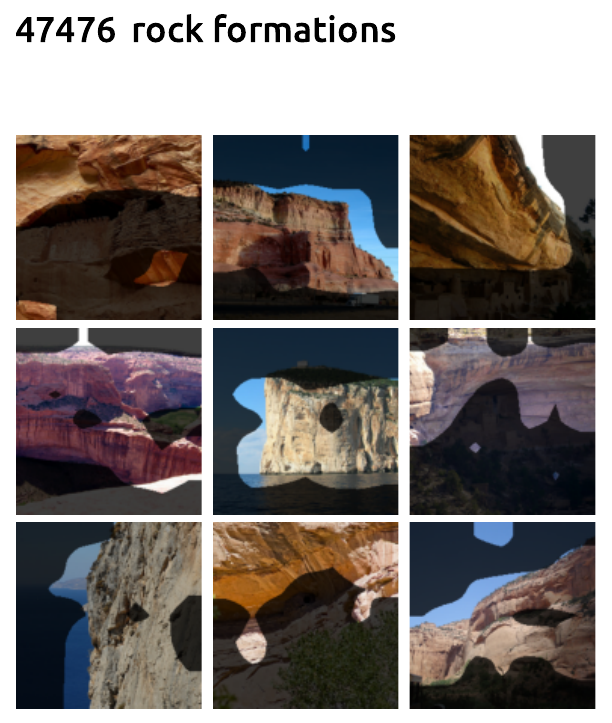}
    \includegraphics[width=0.24\linewidth]{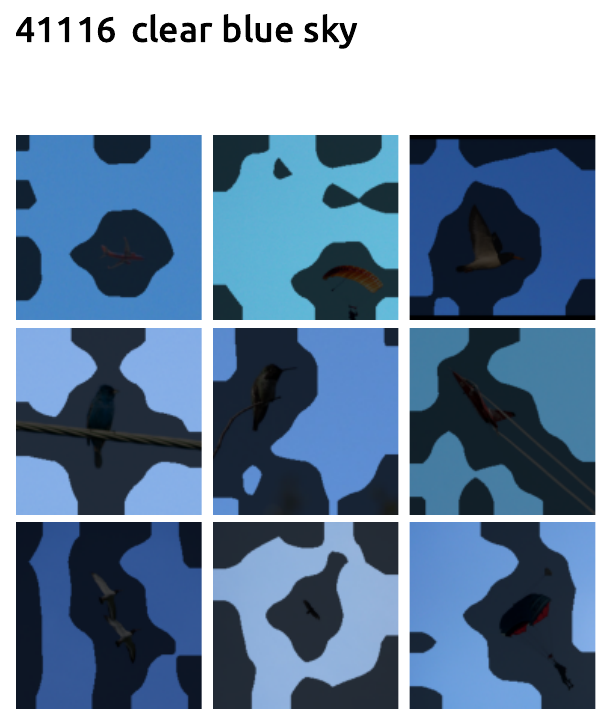}
    \includegraphics[width=0.24\linewidth]{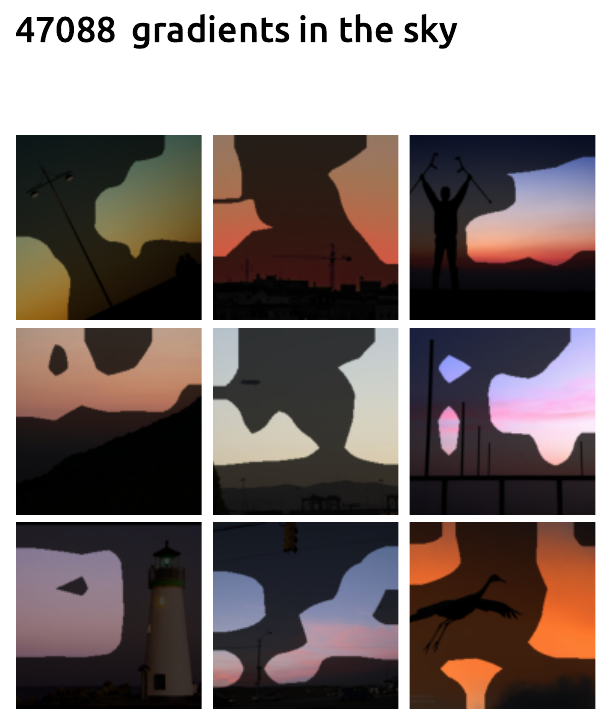}
    \caption{Examples of concept labels with top activating images from ImageNet test for an SAE trained on CLIP ViT-B-32. Nuances between concepts not capturable with unigrams are shown.}
    \label{fig:clip-vit-b-32}
\end{figure}

\section{Robustness of the concept labeling framework components}

To test the robustness of our concept labeling framework, we try different models for the visually grounded captioner and LLM. We use DAM-3B\cite{lian2025describe}\footnote{\url{https://huggingface.co/nvidia/DAM-3B}} to caption top activating images and Llama-3.1-8B-Instruct\cite{grattafiori2024llama}\footnote{\url{https://huggingface.co/meta-llama/Llama-3.1-8B-Instruct}} to extract concepts from captions. We use this setup to label concepts from an SAE trained on the residual stream of layer 11 of CLIP ViT-B-32\footnote{\url{Prisma-Multimodal/sparse-autoencoder-clip-b-32-sae-vanilla-x64-layer-11-hook_resid_post-l1-1e-05}} provided by Prisma\cite{joseph2025prismaopensourcetoolkit}. We present more qualitative examples of concepts with their labels and top activating images in \cref{fig:clip-vit-b-32}. We see additional cases for open-ended concept labeling. Water can be calm, droplets, turbulent, or reflective; rocks can be emphasized as irregularly shaped or as a formation; and skies can be clear and blue or with a gradient.

\section{User studies}

We randomly sample 50 neurons from the last layer of an ImageNet-pretrained ResNet-50. For each neuron we retrieve the top four activating images from ImageNet test and darken regions that do not activate the concept. We then shuffle four options for each neuron: the labels proposed by our framework, MILAN, and DnD; and a random ImageNet label that is not the neuron's class. We have three participants choose the most appropriate label for each neuron, resulting in $150$ selections ($3$ participants $\times$ $50$ neurons). Our framework's label was selected as the most appropriate one $66\%$ of the time, DnD $28\%$, MILAN $6\%$, and the random ImageNet label $0\%$. This study shows that our framework most accurately describes activated visual regions. 

We repeat this user study with four participants and 50 concepts from DN-CBM's SAE, this time randomly shuffling our and DN-CBM's proposed labels as choices. Our label was selected $78\%$ of the time, demonstrating the effectiveness of open-ended labeling.

\section{Fidelity}

For each active DN-CBM SAE concept, we retrieve the top three activating ImageNet test images and shuffle the proposed label and those of the three closest concepts in CAV space. We task a Qwen2.5-VL-3B to select from the choices the label that best describes the exemplars. The ``correct'' label is selected $46\%$ of the time (random guessing is $25\%$) using our labels. Using DN-CBM's labels only gets the ``correct'' label selected $32\%$ of the time. This shows that the labels generated by our framework better predict concept behavior.

\section{Waterbirds hyperparameters}

For the linear classifier for DN-CBM\cite{rao2024discover}, we train for 200 epochs with Adam, a learning rate of $0.1$, an $L_1$ sparsity coefficient of $10$, and a batch size of $512$. For the logistic regression classifier for SpLiCE\cite{bhalla2024interpreting}, we use an $L_1$ coefficient of $0.3$  and an inverse regularization strength of $4$.

\section{Additional label explainability qualitative analysis}

\begin{figure}[t]
    \centering
    \includegraphics[width=0.48\linewidth]{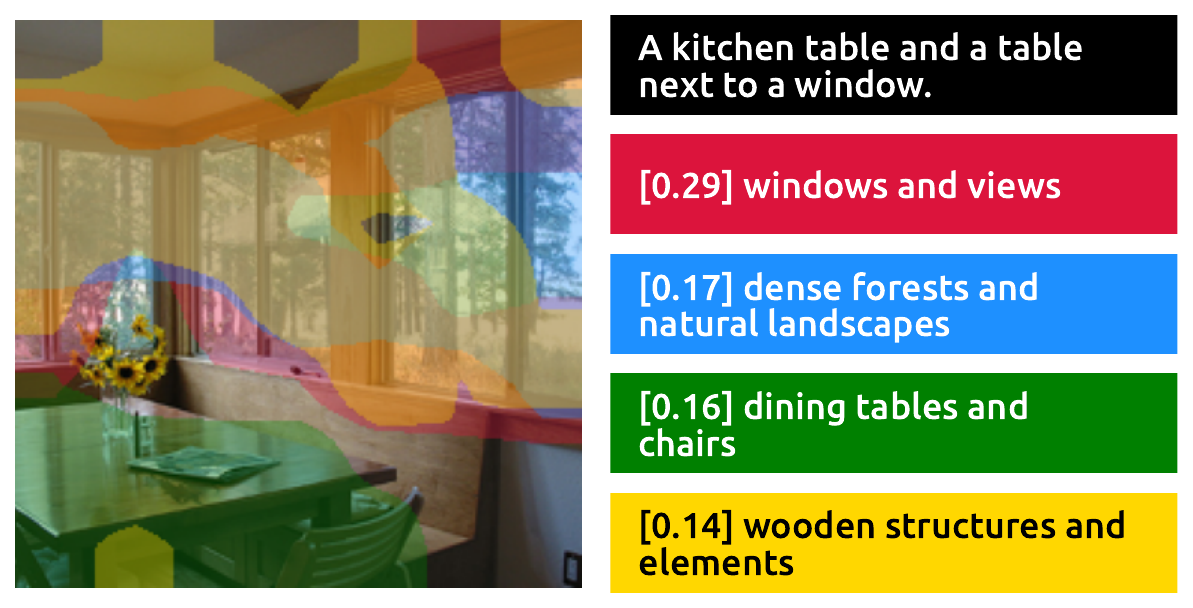}
    \includegraphics[width=0.48\linewidth]{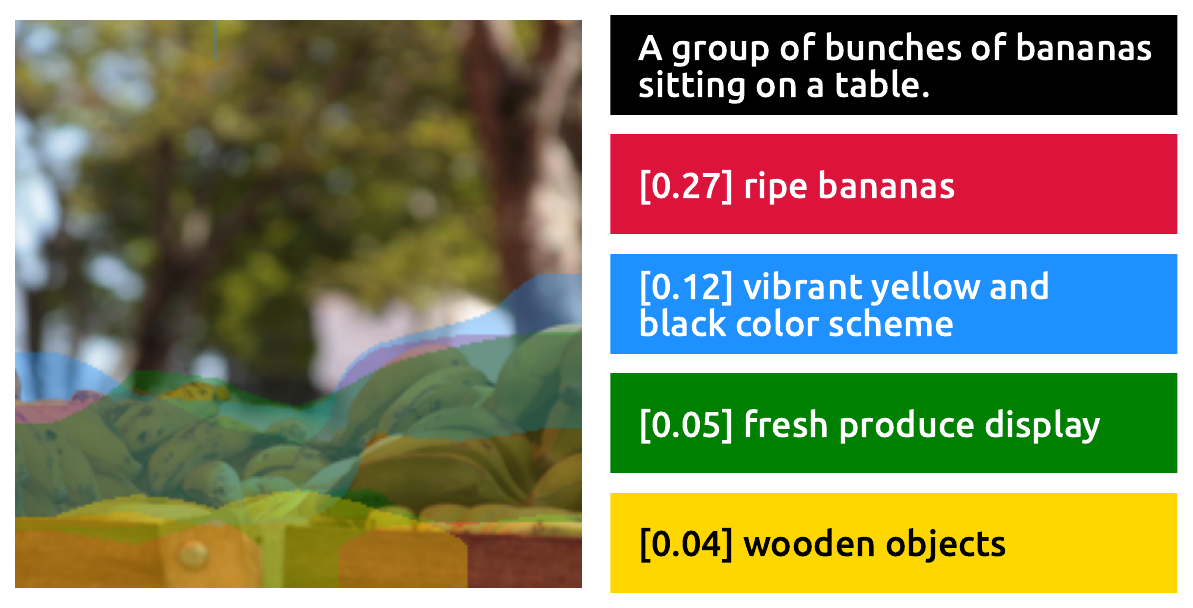}
    \caption{Images from the COCO Karpathy test split with captions predicted by a ClipCap trained with a CLIP ResNet-50. Alongside each image and caption, we show four select concepts with their activations in the DN-CBM SAE space. Each concept is overlaid on the image with a unique color.}
    \label{fig:clipcap}
\end{figure}

To further demonstrate the quality of our concept labels, we train a ClipCap \cite{mokady2021clipcap} on the Karpathy split \cite{karpathy2015deep} of COCO \cite{lin2014microsoft}. We use a CLIP ResNet-50 for the ClipCap, allowing us to use the DN-CBM SAE. We show predicted captions on the test set with select top concepts and their overlaid activation maps in \cref{fig:clipcap}. We see that even in a different task the concepts are able to describe the regions they activate on, and relate to the predicted caption. While our work focuses specifically on shortcut feature intervention in a classification setting, future work can explore our concept intervention framework in other tasks.

\section{Concept extraction prompt}
We include the few-shot prompt for extracting concepts from captions below:

\begin{tcolorbox}[breakable, colback=blue!5, colframe=blue!50!black, width=\textwidth, valign=top]

\ttfamily
\scriptsize
\noindent Given a list of image captions, identify the common concept visualized among the described images.
\newline

Captions: [`A bunch of lavender flowers in a garden.', `The majestic purple plumage of a peacock.', `A lavender candle on a spa table.', `The majestic purple robes of a king.', `Grapes hanging from a vine in a vineyard.', `A collection of amethyst gemstones in a jewelry box.', ``A purple sports jersey with the player's number.'', `A purple orchid in a glass vase.', `Wine glasses filled with a deep purple wine.', `A rich purple carpet in a luxurious room.', `A bunch of plums in a fruit basket.', `A purple crayon lying on a piece of paper.', `A lavender field swaying in the wind.', `The deep purple hue of a ripe concord grape.', ``A royal purple crown on a monarch's head.'']

\{`concept': `the color purple', `explanation': `Most if not all of the captions describe objects and things that are purple.'\}
\newline

Captions: [`A striped shirt hanging on a clothesline.', `The colorful vertical stripes on a barber pole.', `A vintage striped awning above a store entrance.', `The green and white striped socks of a soccer player.', `A zebra in its natural habitat.', `A striped tie lying on a dresser.', `The red and white striped fabric of a candy cane.', ``A striped scarf wrapped around a woman's neck.'', `A striped swimsuit on a beach towel.', `The vertical black and white stripes of a zebra crossing sign.', `A striped hat on a mannequin in a clothing store.', `The green and white striped pajamas on a child.', ``The vertical red and blue stripes of a referee's jersey.'', `A striped blanket on a couch.', `The yellow and black striped bee on a flower.']

\{`concept': `vertical stripes', `explanation': `All of the captions describe objects and things that have vertical stripes, from clothing and animals to signs and objects in nature.'\}
\newline

Captions: [`A sleek, flat television screen displays a vibrant video game.', `The wooden cutting board is covered in sliced vegetables.', `A flat, gray stone is used as a paperweight.', `A row of neatly stacked, flat books on a bookshelf.', `The flat side of a hammer lies on a workbench.', `A flat, round pizza is placed on a plate.', `The keyboard of a laptop computer has a flat, smooth surface.', ``A flat, white canvas awaits the artist's brushstrokes.'', `The flat top of a kitchen island has a few appliances on it.', `A flat, rectangular mirror hangs on a bedroom wall.', `The flat, smooth surface of a lake reflects the surrounding trees.', `A flat, gray stone is used as a stepping stone across a shallow stream.', ``A flat, round coin is held in a person's hand.'', `The flat, smooth surface of a table is cluttered with office supplies.', `A flat, white countertop is covered in a variety of kitchen utensils.']

\{`concept': `the flat surface of objects', `explanation': `Most if not all of the captions describe objects that have a flat surface.'\}
\newline

Captions: [`A delicate seashell on a beach.', `The swirling pattern on a whirlpool in the ocean.', `A nautilus shell in a museum exhibit.', `The shape of a snail shell.', `A whirlpool forms in a stormy sea.', `A spiral staircase in a grand mansion.', `The design on a Mughal-era architectural pattern.', `A spiral galaxy in a space documentary.', `A fingerprint on a crime scene photo.', `The twisted shape of a tornado.', `A spiral notebook lying on a desk.', `A seashell necklace hangs on a wall.', `The shape of a corkscrew.', `The design on a Celtic knotwork.', `A spiral-shaped pastry on a bakery shelf.']

\{`concept': `spiral shapes', `explanation': `All the captions describe objects, patterns, or natural phenomena that exhibit spiral shapes.'\}
\newline

Captions: [`A blanket of snow covers the entire landscape.', `The snowman stands tall in the backyard.', `Snowflakes gently fall from the gray sky.', `The frozen lake reflects the surrounding trees.', ``A child's footprint in the fresh snow.'', `The frosty windowpane sparkles with dew.', `The snow-covered Christmas tree is lit up.', `A pair of ice skates sits on the frozen pond.', `A snowplow clears the road after a heavy storm.', `The mountain peak is capped with a thick layer of snow.', `The snow-covered cabin is surrounded by trees.', `A frozen waterfall cascades down the rocky cliff.', `The snowglobe contains tiny snowflakes and a miniature village.', `A pair of mittens lies on a snowy bench.', `The ski lift takes skiers up the mountain.']

\{`concept': `snow', `explanation': `All of the captions describe scenes or objects related to snow, such as snow-covered landscapes, snowmen, snowflakes, frozen lakes, and winter activities like skiing and ice skating.'\}
\end{tcolorbox}

\section{Target vs shortcut prompt}

We use the MAVias\cite{sarridis2025mavias} prompt to separate target and shortcut concepts. This prompt does not explicitly mention the shortcut feature (\eg water and land backgrounds for Waterbirds), so the framework operates only off of the target class and concepts.

\begin{tcolorbox}[breakable, colback=blue!5, colframe=blue!50!black, width=\columnwidth, valign=top]

\ttfamily

I will provide you with the name of a target class and a large list of tags. Your task is to evaluate the tags and identify only those directly related to the target class. A tag is considered relevant if it describes or is an essential part of the object associated with the class name. 
This includes tags that refer to:
physical components, defining features, inherent characteristics, and essential behaviors or functions of the object.
For example, if the target class is ``bee," tags like ``insect," ``wing," and ``buzz," are relevant because they describe core aspects of what a bee is or does.

Conversely, a tag is irrelevant if it refers to elements that are not an intrinsic part of the object. 
Irrelevant tags may include: 
background details, environmental context, colors (unless a defining characteristic), lighting, textures, other objects, or other non-essential contextual elements.
For example, in the case of the class ``bee," tags like ``sky," ``flower," or ``blue" would be irrelevant, as they describe the environment or background rather than the bee itself. 

Also, note that when it comes to humans, attributes like gender, race, age, religion, or other personal characteristics are considered irrelevant unless they are essential to identify the target class. 

Please output only the relevant tags in JSON format only (i.e., \{

relevant\_tags: [

the list of tags

] 

\}).

Target class: \{\}

Tags: \{\}
\end{tcolorbox}

\end{document}